\documentclass{article}
\pdfoutput=1
\usepackage{iclr2027_conference,times}

\usepackage{amsmath,amsfonts,bm}

\def\eqref#1{equation~\ref{#1}}
\def\1{\bm{1}}

\DeclareMathAlphabet{\mathsfit}{\encodingdefault}{\sfdefault}{m}{sl}
\SetMathAlphabet{\mathsfit}{bold}{\encodingdefault}{\sfdefault}{bx}{n}

\usepackage{hyperref}
\usepackage{url}
\usepackage{graphicx}
\usepackage{booktabs}
\usepackage{multirow}
\usepackage{xcolor}
\usepackage{adjustbox}
\usepackage{amssymb}
\usepackage{algorithm}
\usepackage{algorithmic}

\newcommand{\method}{SparseDFlash}

\title{\method{}: Dynamic Context Retrieval for Long-Video Speculative Decoding}

\author{Won Young Jhoo, Youngjae Cho, Jongsuk Kim$^{\dagger}$\\
PYLER\\
\texttt{\{iji.jhoo, youngjae.cho, js.kim\}@pyler.tech}}

\iclrfinalcopy

\begin{document}

\maketitle
\begingroup
\renewcommand{\thefootnote}{$\dagger$}
\footnotetext{Corresponding author.}
\endgroup

\begin{abstract}
Block-diffusion drafters accelerate speculative decoding through
parallel token prediction, but repeatedly attending to long video
contexts can make drafting a bottleneck to overall speedup.
Existing approaches reduce this overhead by restricting the draft
context through sliding-window attention or visual token pruning.
However, permanently discarding context can remove evidence needed
for subsequent predictions. This limitation is particularly relevant
to long videos, where successive predictions may depend on different,
temporally distant events. We introduce \method{}, an attention framework for efficient long-video
speculative decoding that reuses the drafter's existing attention
parameters without introducing additional learnable parameters.
The framework preserves the complete context while dynamically
restricting attention to evidence relevant to each drafting step.
This allows the drafter to revisit distant evidence as generation
progresses without repeatedly attending to the entire context.
We further address a limitation of naive raster-order block
construction, which can separate spatiotemporally adjacent visual
tokens across retrieval blocks. Locality-aware ordering based on a
three-dimensional Hilbert curve organizes these blocks according
to the video's spatial and temporal structure.
The framework preserves the target model's output distribution
through standard speculative verification.
Experiments on long-video description tasks using videos from four video understanding benchmarks show that \method{} achieves state-of-the-art performance across all four benchmarks with both Qwen3-VL-8B and Qwen3.5-9B, while consistently outperforming the full-attention drafter using the same checkpoint.
\end{abstract}

\section{Introduction}

Speculative decoding (SD) \citep{leviathan2023, chen2023}
accelerates autoregressive generation by verifying multiple
draft candidates in a single target-model pass.
Its benefit depends on the target computation saved relative
to the overhead of producing and verifying those candidates.
Block-diffusion drafters such as DFlash \citep{dflash} reduce
drafting latency by predicting a block of tokens in parallel,
conditioned on context features from the target model.

Long-video inputs introduce a substantial cost within each
drafting step.
Although the number of draft queries is fixed, full context
attention requires them to attend to a growing number of visual
keys and values.
These cached states must be read repeatedly throughout
generation, increasing both memory traffic and attention
computation.
Consequently, even a lightweight parallel drafter can incur
substantial latency on long video contexts, limiting the
end-to-end benefit of speculative decoding.

Sliding-window attention bounds this repeated context access
by restricting attention to recent tokens.
Visual speculative decoding methods also reduce drafting cost
through token pruning or compression
\citep{specvlm_video, vispec}.
For long-video understanding, however, the evidence needed
during generation is not necessarily recent.
Successive parts of a response may refer to different events,
objects, or actions distributed throughout the video.
A context budget allocated only by recency or fixed before
generation may therefore exclude details needed by later
predictions.
Such omissions can reduce draft acceptance and offset the
savings from cheaper attention.

Speculative decoding permits restricted context access during
drafting while retaining the full context for target verification.
DFlash additionally provides the drafter with cached context
features extracted from the target model.
These features allow the drafter to revisit earlier evidence
if they remain available throughout generation.
We introduce \method{}, a sparse context attention framework
that retains the complete draft context and dynamically selects
blocks to read at each drafting step.
The initial context and recent window remain accessible, while
retrieved blocks supply evidence from more distant positions.
Selection uses the drafter's existing attention projections,
and blocks omitted at one step remain available for later
retrieval.
The target model continues to use its full context and standard
verification procedure, preserving its output distribution.

Effective retrieval for parallel video drafting requires
accounting for both the draft queries and the structure of the
visual context.
Sharing a retrieved block set across draft positions supports
efficient KV access, but the selection must serve their
different context needs.
We use prefix-aware aggregation to combine routing scores
across these positions, emphasizing early predictions because
verification accepts only a prefix of the proposed tokens.
Later queries still contribute evidence needed by subsequent
predictions.
For the visual context, frame-major serialization can place
spatially or temporally neighboring tokens in different
retrieval blocks.
We therefore use locality-aware reordering based on a
three-dimensional Hilbert traversal to construct blocks that
better preserve these neighborhoods.
Both refinements improve block retrieval without introducing
learnable parameters or requiring additional training.

We evaluate \method{} with Qwen3-VL-8B-Instruct and Qwen3.5-9B
on video description workloads constructed from four video
understanding benchmarks.
Compared with full-attention DFlash using identical drafter
weights, \method{} improves average end-to-end speedup, with
larger gains on benchmarks containing longer video contexts.
We also apply sparse context attention to an official
pre-trained DFlash checkpoint on long-context text tasks.
The resulting improvements in acceptance and speedup demonstrate
its applicability beyond video drafting without additional
training. Our contributions are summarized as follows:
\begin{itemize}
    \item We propose \method{}, a sparse context attention
    framework for long-video speculative decoding that
    dynamically retrieves context while retaining the complete
    history for subsequent access.

    \item We introduce prefix-aware aggregation and
    locality-aware reordering to improve retrieval for parallel
    video drafting, accounting for prefix acceptance and
    spatiotemporal structure without additional parameters
    or training.

    \item We demonstrate that sparse context attention can be
applied to block-diffusion drafters trained with full attention,
allowing the same model to use dense or sparse context attention
according to context length without additional training.
\end{itemize}

\section{Related work}
\label{sec:related}

\subsection{Speculative decoding}

Speculative decoding accelerates language-model inference by verifying tokens proposed by a
lightweight draft \citep{leviathan2023, chen2023}; verification is exact, so the target's
output distribution is preserved at any temperature. Recent methods increase drafting
parallelism through multiple prediction heads \citep{medusa}, feature-level drafts with
tree-structured candidates \citep{eagle, eagle3}, or diffusion-based generation \citep{bd3lm}.
Block-diffusion drafters such as DFlash \citep{dflash} predict multiple response positions in
parallel and have them verified in a single target-model pass, an arrangement Domino
\citep{domino} extends with a causal encoder and a correction head. While these approaches
reduce sequential drafting overhead, the draft model still attends to the full prefilling
context, which becomes costly for long video inputs.

\subsection{Video speculative decoding}

Multimodal speculative decoding extends draft-and-verify inference to vision-language models. Existing approaches reduce drafting cost through modality-aware draft architectures \citep{massv}, visual-token reduction before or during drafting \citep{vispec, specvlm_video}, which builds on the broader token-reduction literature for VLM inference \citep{fastv, visionzip, prunevid, dycoke, holitom}, selective or indirect use of visual context \citep{sparrow, hivis}, or relaxed verification \citep{lvspec}. These methods demonstrate that visual processing is an important source of drafting latency. They differ in
what the drafter ends up seeing: SpecVLM and ViSpec fix a reduced visual input before
generation, whereas Sparrow removes visual keys and values from draft attention and lets the
drafter receive visual information indirectly through the target's text hidden states as
generation proceeds. Our work instead addresses the drafter's long-context attention cost
directly: the whole context stays stored and reachable, and each draft block retains a local
window while dynamically retrieving a fixed number of remote blocks.
STD \citep{std} also drafts sparsely and verifies densely, but drafts with the target itself
on visual KV entries fixed at prefill, whereas \method{} re-selects blocks at every step for a
separate parallel drafter. DyCoke \citep{dycoke} prunes the target's own KV cache without
verification and is therefore lossy.

\subsection{Sparse attention}

Sparse-attention methods reduce long-context computation through local windows, blockwise
compression, and query-dependent key-value selection \citep{streamingllm, h2o, quest,
infllm}, with a more recent line making the sparsity native to training \citep{nsa, moba,
seerattention, infllmv2}. Representative approaches use compact block representations,
typically a mean over the block's keys, to estimate relevance and retrieve a small subset of
full-resolution keys and values. Most existing methods redesign the attention mechanism of the
primary language model for general long-context processing. In contrast, we apply sparse
attention only into the speculative drafter, where the objective is to minimise draft latency
while preserving target acceptance, and where the unit of selection is a jointly generated and
prefix-verified draft block rather than an individual query. The proposed inference
procedure keeps the pre-trained drafter frozen and also changes visual block membership
through a geometric ordering of the video token grid.
Hilbert orderings also form locality-preserving blocks for sparse attention in video
diffusion transformers \citep{jenga, dfsattn}, on a fixed latent grid within a denoising step.
Jenga scores key blocks with the mean query of each query block, whereas we aggregate
per-position relevance with prefix-aware weights during causal decoding.

\section{Preliminaries}
\label{sec:preliminaries}

Speculative decoding accelerates an autoregressive target model by verifying multiple
candidates from a lightweight draft model in parallel \citep{leviathan2023, chen2023}. Let
$\tau$ denote the average number of tokens advanced per verification step, including the
additional target token. The average decoding latency per generated token is
\begin{equation}
    L_{\mathrm{SD}}
    = \frac{T_{\mathrm{draft}}+T_{\mathrm{verify}}}{\tau},
    \label{eq:sd-latency}
\end{equation}
where the two terms denote average drafting and verification time per step. This expression
excludes prefill and separates the effects of draft latency and acceptance length.
Verification is exact at any temperature: the target samples a token at every drafted
position (the argmax at $T=0$), the longest matching draft prefix is accepted, and the target's
own token is emitted at the first mismatch, so the output distribution equals that of
autoregressive decoding.

DFlash \citep{dflash} uses a block-diffusion drafter to predict masked future tokens in one
forward pass. Each block contains one clean anchor token and $P$ prediction positions, with
bidirectional attention within the block. The drafter conditions on fused hidden features from
selected target layers, which are projected into the keys and values of every draft layer.
Full attention therefore reads the complete target context at every speculation step. We
retain DFlash's parallel drafting and target verification, and replace this full context
access with sparse retrieval while keeping the compatible pre-trained draft checkpoint frozen.

\section{Method}
\label{sec:method}

\begin{figure}[t]
\centering
\includegraphics[width=\linewidth]{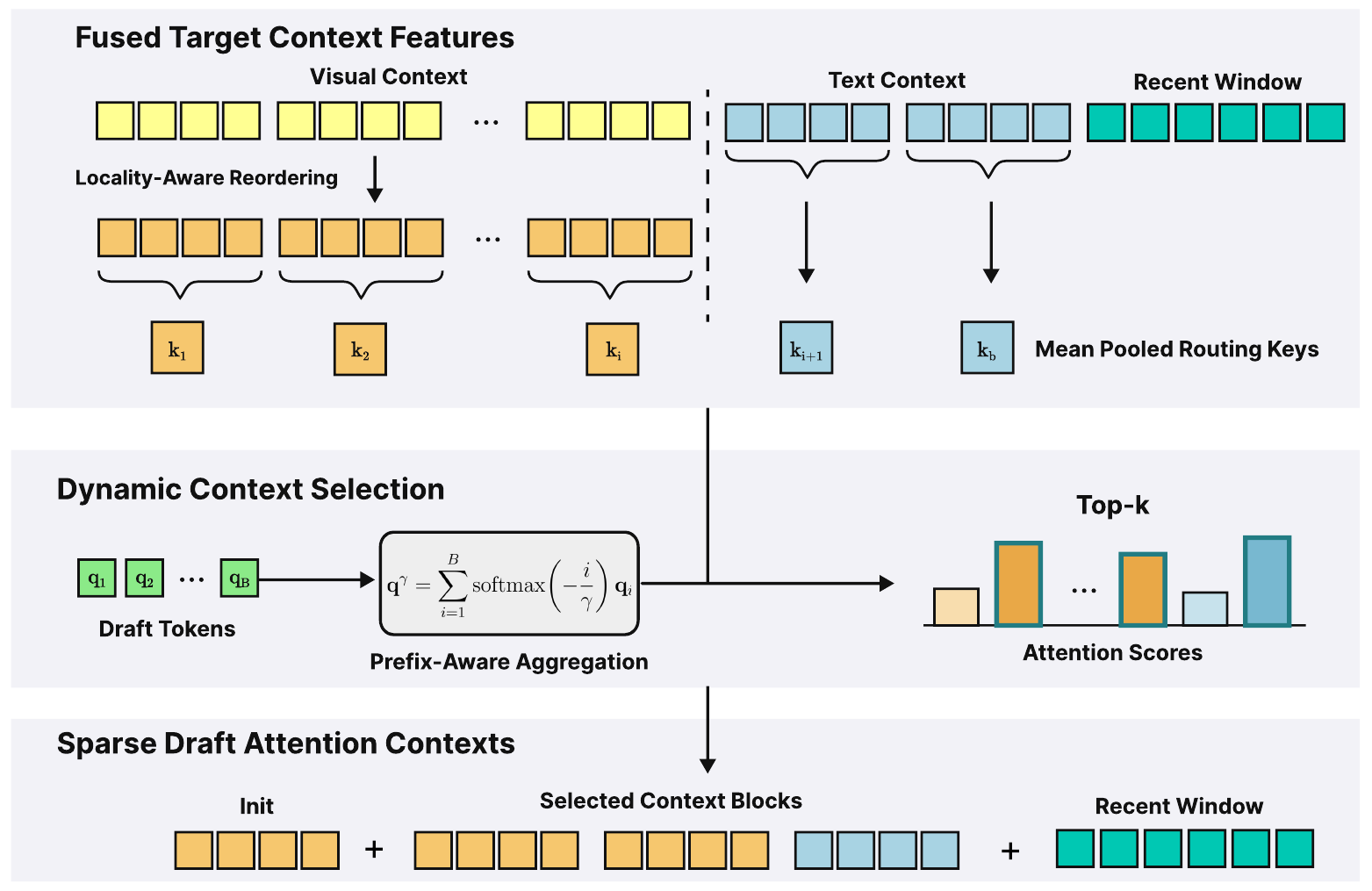}
\caption{\textbf{Overview of \method{}.}
Locality-aware reordering groups visual tokens into blocks.
Prefix-aware routing dynamically selects context blocks, which
the drafter attends to together with the initial segment and recent window.}
\label{fig:method}
\end{figure}

\method{} reduces the context accessed by a DFlash drafter
through sparse context attention, prefix-aware block routing,
and locality-aware reordering.
It reuses the drafter's existing projections, introduces no
learnable parameters, and requires no additional training.
Target verification remains unchanged.
The window size $w$, retrieval block size $c$, block budget $K$,
and position-decay scale $\gamma$ are fixed inference
hyperparameters.
Figure~\ref{fig:method} provides an overview.

\subsection{Sparse Context Attention}
\label{sec:access}

At an anchor position $a$, let $\mathcal{C}_{\mathrm{init}}$
denote the initial context block and $\mathcal{W}_a$ the recent
context window, containing at most $c$ and $w$ tokens,
respectively.
We partition the stored context into retrieval blocks
$\{\mathcal{C}_b\}$ of at most $c$ tokens.
The initial block and recent window provide persistent context,
while additional blocks are selected dynamically according
to the draft queries.

Let $\mathcal{R}_a$ denote the eligible remote blocks under
the router's prefix and window constraints, excluding the
initial block.
Given a block budget $K$, we retain the initial block and select
up to $K-1$ additional blocks $\mathcal{B}_a$:
\begin{equation}
    \mathcal{M}_a
      = \operatorname{Concat}\!\left(
          \mathcal{W}_a,\,
          \mathcal{C}_{\mathrm{init}},\,
          \{\mathcal{C}_b\}_{b\in\mathcal{B}_a}
        \right),
    \qquad
    |\mathcal{B}_a|=\min(K-1,|\mathcal{R}_a|).
    \label{eq:sparse-memory}
\end{equation}
Here, $\operatorname{Concat}$ denotes concatenation of the
corresponding token lists.
The budget $K$ includes the initial block, so $K=1$ disables
remote retrieval.
The selected context and current draft block share a single
attention softmax, with bidirectional attention retained
within the draft block.

Selection is performed independently in each draft layer.
Query heads sharing a key-value head use a common block set,
with a full-resolution context access budget of at most
$w+Kc$ tokens per group, excluding the current draft block.
Selected blocks are read at their original token resolution;
pooling is used only to compute routing scores.
All historical states remain stored, and routing scans the
pooled block keys, so KV storage and routing cost still grow
with context length.

Gathering the selected KV entries into a contiguous buffer
before attention would introduce additional memory reads
and writes at every draft step.
We therefore fuse indexed KV access and attention computation
in a Triton kernel.
The kernel reads the window and selected blocks directly from
the cache under a shared online-softmax state, avoiding an
intermediate gathered KV buffer.
Implementation details are provided in
Appendix~\ref{app:kernel}.

\subsection{Prefix-Aware Routing}
\label{sec:routing}

Consider one draft layer at anchor position $a$ and a group
$\mathcal{G}$ of query heads sharing a key-value head.
Let $\mathbf{k}_j$ denote the context key at token $j$ and
$\mathbf{q}_{i,h}$ the query at block position
$i\in\{1,\ldots,P\}$ in head $h$.
The $P$ positions include the known anchor token at $i=1$
and the remaining masked positions.

We represent each context block by its mean key and compute
a relevance distribution over eligible remote blocks for each
query position:
\begin{equation}
\begin{aligned}
    \bar{\mathbf{k}}_b
      &= \frac{1}{|\mathcal{C}_b|}
         \sum_{j\in\mathcal{C}_b}\mathbf{k}_j,\\
    p_{i,b}
      &= \frac{1}{|\mathcal{G}|}
         \sum_{h\in\mathcal{G}}
         \operatorname{softmax}_{b\in\mathcal{R}_a}
         \left(
           \frac{\mathbf{q}_{i,h}^{\top}\bar{\mathbf{k}}_b}
                {\sqrt{d_{\mathrm{head}}}}
         \right).
\end{aligned}
\label{eq:block-routing}
\end{equation}
Each head is normalized over the eligible blocks before
its scores are averaged within the group.

Speculative verification accepts only a prefix of the proposed
tokens: an error at an early candidate position prevents later
candidates from being accepted.
We therefore aggregate routing scores with exponentially
decaying weights, emphasizing the anchor and early draft
positions while retaining contributions from later queries:
\begin{equation}
\begin{aligned}
    r_b
      &= \sum_{i=1}^{P}\omega_i p_{i,b},
    \qquad
    \omega_i
      = \frac{\exp(-(i-1)/\gamma)}
             {\sum_{j=1}^{P}\exp(-(j-1)/\gamma)},\\
    \mathcal{B}_a
      &= \operatorname{TopK}_{\min(K-1,|\mathcal{R}_a|)}(r).
\end{aligned}
\label{eq:prefix-routing}
\end{equation}
The decay scale $\gamma>0$ controls the emphasis on early
positions.
We set $\gamma=7$, matching the decay scale used for
position-wise loss weighting in DFlash training \citep{dflash}.
The selected blocks are shared across query positions and
heads within the group.
When $K=1$ or $\mathcal{R}_a$ is empty, remote scoring is
skipped and $\mathcal{B}_a=\varnothing$.

\subsection{Locality-aware Reordering}
\label{sec:hilbert}

Text-oriented sparse attention methods, such as NSA~\cite{nsa} construct retrieval blocks from consecutive tokens.
For video, however, sequence adjacency does not fully capture
spatiotemporal locality. Frame-major raster order separates
corresponding patches in adjacent frames by $HW$ visual-token
positions, while blocks crossing row or frame boundaries can
contain spatially distant patches.
Pooling these tokens into a single routing key can obscure
local visual information.
We therefore reorder visual tokens before block construction
to group spatiotemporally neighboring patches.

\begin{figure}[t]
\centering
\includegraphics[width=0.9\linewidth]{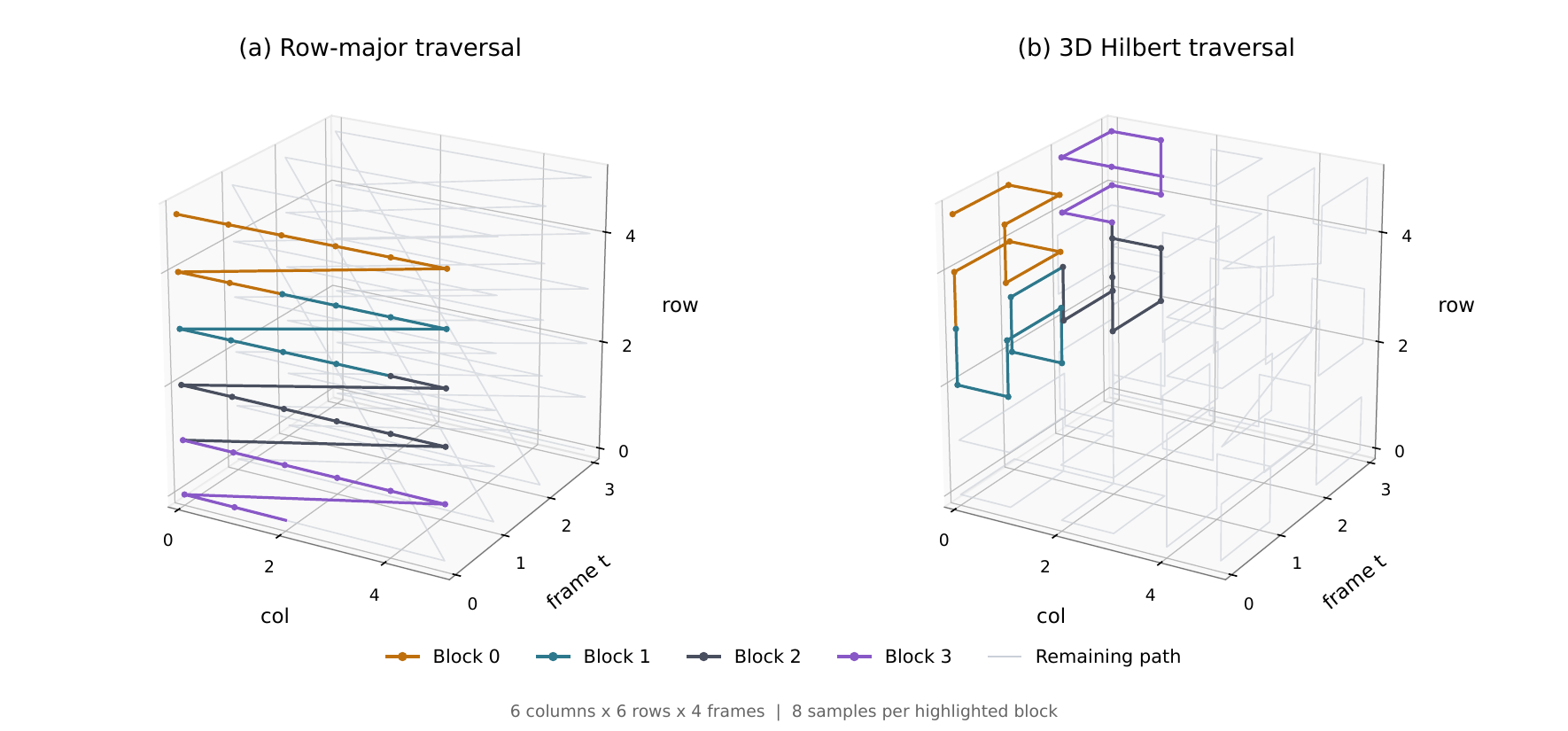}
\caption{\textbf{Raster and Hilbert traversal on a
$6\times6\times4$ grid.}
Colors indicate consecutive groups of eight tokens, and
gray denotes the remaining path.}
\label{fig:ordering}
\end{figure}

Given a post-merge visual grid of size $(T,H,W)$, we group
$C$ consecutive temporal slices and traverse each
$C\times H\times W$ volume using a 3D Gilbert curve
\citep{cerveny_gilbert}, a generalization of the Hilbert curve \cite{hilbert1891}
to rectangular grids.
The traversal recursively subdivides the volume and adjusts
the traversal direction within each subvolume to preserve
locality across their boundaries.
Consecutive tokens along this path thus tend to occupy
nearby locations in both space and time
(Figure~\ref{fig:ordering}).
We concatenate the traversals in chronological group order
and partition the resulting sequence into retrieval blocks
of $c$ tokens.
Here, $C$ controls the temporal span of each traversal,
whereas $c$ determines the retrieval block size.
This construction encourages each mean-pooled routing key
to summarize a local spatiotemporal region.

\section{Experiments}
\label{sec:experiments}

\subsection{Experimental Setup}
\label{sec:setup}

\paragraph{Models and baselines.}
We evaluate \method{} with Qwen3-VL-8B-Instruct and Qwen3.5-9B as main target vision language models and compare against
DFlash \citep{dflash}, MSD \citep{msd}, SpecVLM \citep{specvlm_video}, and ViSpec
\citep{vispec}. DFlash and \method{} use the same underlying DFlash checkpoint; \method{}
enables sparse retrieval and Gilbert 3D reordering only at inference, with all weights
frozen. SpecVLM is evaluated in the self-speculative decoding (Self-SD) setting and has no
separately trained drafter. As the SpecVLM implementation does not support inference at temperature $T=1$, we evaluate it only at $T=0$.

\paragraph{Tasks and benchmarks.}
We evaluate speculative decoding on video captioning and video description
tasks, which elicit long responses, using videos from VDC \citep{vdc},
MVBench \citep{mvbench}, LongVideoBench \citep{longvideobench}, and
Video-MME \citep{videomme}. The original multiple-choice prompts in
MVBench, LongVideoBench, and Video-MME yield short answer selections,
providing too few decoding steps to adequately assess decoding efficiency.
Following the description-based evaluation protocol of SpecVLM
\citep{specvlm_video}, we use a common prompt across all four datasets:
"Please provide a detailed description of the video, focusing on the
main subjects, their actions, and the background scenes."
For each dataset, we retain videos at least $60$ seconds long and sample
$50$ videos uniformly across video durations, except MVBench which has total 32 vidoes over 60 seconds.

\paragraph{Training.}
For a fair comparison, we train the DFlash, MSD, and ViSpec
drafters on the same data, with responses generated by the
corresponding target model.
We first train the DFlash drafter for three epochs on a mixture
of video instruction data from LLaVA-Hound \citep{llavahound}
and text conversations from ShareGPT.
We then fine-tune it for $6{,}250$ steps on LLaVA-Video
\citep{llavavideo}, increasing the maximum training sequence
length from $8{,}192$ to $16{,}384$ tokens.
Both stages follow the DFlash training procedure, using full
context attention, a draft block size of 16, and cross-entropy loss.
We evaluate full-attention DFlash and \method{} using the same
checkpoint.

\paragraph{Implementation details.}
All inference experiments are conducted on a single NVIDIA B200 GPU.
We set the video sampling rate to $2$\,fps,
with a maximum of $768$ frames per video. We evaluate at temperatures
$0$ and $1$, with a maximum generation length of $512$ tokens.
We use a draft block size of $16$ for both DFlash and \method{}. We adjusts the maximum pixel budgets to 96Mi (about 49K tokens per video) to evaluate on long-video setting.
Unless otherwise specified, \method{} uses $w=512$, $c=32$, $K=64$, and $\gamma=7$.

\paragraph{Metrics.}
We report average acceptance length $\tau$, including the additional
target token, and end-to-end speedup relative to autoregressive decoding
under the same target and sampling configuration.
Timing covers the full generation call, including visual encoding, target prefill, drafting,
and verification. End-to-end speedup is the mean per-clip throughput ratio to autoregressive
decoding, and decode-only speedup excludes target prefill.

\subsection{Comparison with Baselines}
\label{sec:main-results}

\begin{table}[t]
\centering
\caption{Average acceptance length ($\tau$) and end-to-end speedup on Long-video benchmarks with Qwen3-VL-8B-Instruct and Qwen3.5-9B.
Speedup is relative to autoregressive decoding on the same videos. DFlash and \method{} shares same draft model weights.}
\label{tab:main}
\footnotesize
\setlength{\tabcolsep}{2.5pt}
\renewcommand{\arraystretch}{1.08}
\begin{adjustbox}{max width=\linewidth,center}
\begin{tabular}{@{}ll*{10}{c}@{}}
\toprule
\multirow{2}{*}{Model} & \multirow{2}{*}{Method}
& \multicolumn{2}{c}{VDC}
& \multicolumn{2}{c}{MVBench}
& \multicolumn{2}{c}{LongVideoBench}
& \multicolumn{2}{c}{Video-MME}
& \multicolumn{2}{c}{Avg.} \\
\cmidrule(lr){3-4}\cmidrule(lr){5-6}\cmidrule(lr){7-8}
\cmidrule(lr){9-10}\cmidrule(lr){11-12}
& & $\tau$ & Speedup & $\tau$ & Speedup & $\tau$ & Speedup
  & $\tau$ & Speedup & $\tau$ & Speedup \\
\midrule
\multicolumn{12}{c}{Temperature $=0$} \\
\midrule
\multirow{5}{*}{\shortstack[l]{Qwen3-VL\\8B}}
& MSD       & 2.940 & $0.421\times$ & 2.748 & $0.413\times$ & 2.212 & $0.126\times$ & 2.350 & $0.358\times$ & 2.563 & $0.330\times$ \\
& SpecVLM   & \textbf{4.178} & $0.740\times$ & \textbf{4.039} & $0.762\times$ & \textbf{3.753} & $0.367\times$ & \textbf{3.846} & $0.605\times$ & \textbf{3.954} & $0.619\times$ \\
& ViSpec    & 2.897 & $0.574\times$ & 2.605 & $0.513\times$ & 1.966 & $0.236\times$ & 2.159 & $0.582\times$ & 2.407 & $0.476\times$ \\
\cmidrule(lr){2-12}
& DFlash    & 3.666 & $2.788\times$ & 3.231 & $2.439\times$ & 2.810 & $1.126\times$ & 2.921 & $1.342\times$ & 3.157 & $1.924\times$ \\
& \method{} & 3.670 & $\mathbf{2.843\times}$ & 3.221 & $\mathbf{2.458\times}$ & 2.758 & $\mathbf{1.823\times}$ & 2.870 & $\mathbf{1.953\times}$ & 3.130 & $\mathbf{2.269\times}$ \\
\midrule
\multirow{5}{*}{\shortstack[l]{Qwen3.5\\9B}}
& MSD       & 2.515 & $0.407\times$ & 2.483 & $0.399\times$ & 2.219 & $0.109\times$ & 2.394 & $0.280\times$ & 2.403 & $0.299\times$ \\
& SpecVLM   & \textbf{3.233} & $0.321\times$ & \textbf{3.101} & $0.331\times$ & \textbf{3.166} & $0.239\times$ & \textbf{3.240} & $0.303\times$ & \textbf{3.185} & $0.299\times$ \\
& ViSpec    & 2.615 & $0.732\times$ & 2.615 & $0.709\times$ & 2.318 & $0.235\times$ & 2.459 & $0.292\times$ & 2.502 & $0.492\times$ \\
\cmidrule(lr){2-12}
& DFlash    & 2.797 & $1.189\times$ & 2.940 & $1.240\times$ & 2.716 & $1.049\times$ & 2.673 & $1.064\times$ & 2.782 & $1.136\times$ \\
& \method{} & 2.815 & $\mathbf{1.201\times}$ & 2.947 & $\mathbf{1.247\times}$ & 2.803 & $\mathbf{1.146\times}$ & 2.716 & $\mathbf{1.182\times}$ & 2.820 & $\mathbf{1.194\times}$ \\
\midrule
\multicolumn{12}{c}{Temperature $=1$} \\
\midrule
\multirow{4}{*}{\shortstack[l]{Qwen3-VL\\8B}}
& MSD       & 2.352 & $0.384\times$ & 2.079 & $0.321\times$ & 1.575 & $0.078\times$ & 1.766 & $0.330\times$ & 1.943 & $0.278\times$ \\
& ViSpec    & 2.299 & $0.794\times$ & 1.821 & $0.634\times$ & 1.410 & $0.155\times$ & 1.572 & $0.545\times$ & 1.776 & $0.532\times$ \\
\cmidrule(lr){2-12}
& DFlash    & \textbf{2.643} & $2.093\times$ & \textbf{2.434} & $1.887\times$ & \textbf{2.073} & $0.878\times$ & \textbf{2.183} & $1.036\times$ & \textbf{2.333} & $1.474\times$ \\
& \method{} & 2.590 & $\mathbf{2.093\times}$ & 2.395 & $\mathbf{1.921\times}$ & 2.042 & $\mathbf{1.499\times}$ & 2.103 & $\mathbf{1.555\times}$ & 2.283 & $\mathbf{1.767\times}$ \\
\midrule
\multirow{4}{*}{\shortstack[l]{Qwen3.5\\9B}}
& MSD       & 2.257 & $0.380\times$ & 2.146 & $0.351\times$ & 1.897 & $0.100\times$ & 1.961 & $0.212\times$ & 2.065 & $0.261\times$ \\
& ViSpec    & 2.319 & $0.679\times$ & 2.224 & $0.640\times$ & 1.918 & $0.207\times$ & 2.028 & $0.193\times$ & 2.122 & $0.430\times$ \\
\cmidrule(lr){2-12}
& DFlash    & 2.519 & $1.080\times$ & 2.484 & $1.064\times$ & 2.336 & $0.931\times$ & \textbf{2.411} & $0.956\times$ & 2.438 & $1.008\times$ \\
& \method{} & \textbf{2.527} & $\mathbf{1.088\times}$ & \textbf{2.545} & $\mathbf{1.093\times}$ & \textbf{2.344} & $\mathbf{1.011\times}$ & 2.364 & $\mathbf{1.005\times}$ & \textbf{2.445} & $\mathbf{1.049\times}$ \\
\bottomrule
\end{tabular}
\end{adjustbox}
\end{table}

Table~\ref{tab:main} compares \method{} with the baselines across
four video benchmarks.
\method{} uses the same draft architecture and checkpoint weights
as DFlash, changing only how the drafter accesses the context.
On Qwen3-VL-8B, \method{} achieves average end-to-end speedups of
$2.269\times$ and $1.767\times$ at temperatures 0 and 1,
respectively, compared with $1.924\times$ and $1.474\times$
for full-attention DFlash.
On Qwen3.5-9B, the average speedup increases by 5.1\% and 4.1\%,
respectively.
These gains are obtained while maintaining average acceptance
lengths close to those of DFlash on Qwen3-VL-8B and slightly
improving acceptance on Qwen3.5-9B.

The advantage over full-attention DFlash is more pronounced on
LongVideoBench and Video-MME, whose inputs are substantially
longer than those of VDC and MVBench.
On Qwen3-VL-8B, \method{} is $1.6\times$--$1.7\times$ faster
than DFlash on LongVideoBench at both temperatures and
$1.5\times$ faster on Video-MME.
This pattern is consistent with the growing cost of full-context
draft attention as input length increases.
Qwen3.5-9B also shows larger gains on the longer benchmarks.

The lower speedups on Qwen3.5-9B partly reflect its higher
verification overhead relative to single-token decoding.
In our implementation, recurrent state updates in its
GatedDeltaNet layers limit the efficiency of verifying a
16-token block compared with the full-attention target. This reduces the overall benefit of speculative decoding,
even when draft attention is accelerated.
A per-phase breakdown confirms this: verification costs about two autoregressive steps on
Qwen3.5-9B, mostly in the GatedDeltaNet layers, versus one on Qwen3-VL-8B
(Appendix~\ref{app:breakdown}). Faster hybrid verification \citep{hybridspec} is potentially complementary.

MSD, SpecVLM, and ViSpec accept multiple tokens per verification
cycle, yet do not achieve end-to-end acceleration in our setting.
This suggests that the savings from fewer target-model calls
can be offset by the cost of producing and verifying the drafts.
Their autoregressive drafting requires successive forward passes,
each incurring computation and context access.
These costs accumulate within each speculation cycle and can
become substantial with long video inputs, explaining why
acceptance gains need not translate into wall-clock speedups.

\paragraph{Query-driven question answering.}
We also evaluate query-driven reasoning with Qwen3-VL-8B at $T=0$. On Video-MME, we pair the 50
videos of Table~\ref{tab:main} with their original multiple-choice questions and a reasoning
prompt. On MINERVA \citep{minerva}, whose open-ended questions combine evidence from several
parts of a video, we evaluate 50 questions on videos ranging from 81 seconds to 1.7 hours, with
a median duration of 6.1 minutes. Prompts contain about 47K tokens on Video-MME and a median of
about 44K tokens on MINERVA. Table~\ref{tab:qa} shows that \method{} raises the end-to-end
speedup over DFlash from $1.235\times$ to $1.623\times$ on Video-MME and from $1.346\times$ to
$1.976\times$ on MINERVA at comparable acceptance length. DFlash and \method{} outputs are
identical on all 50 Video-MME questions and on 47 of the 50 MINERVA questions. The prompts and
the sampling protocol are given in Appendix~\ref{app:qa}.

\begin{table}[!ht]
\centering
\small
\caption{Query-driven video QA (Qwen3-VL-8B, $T=0$). Output length is the mean (Video-MME) or
median (MINERVA) number of generated tokens. Speedup is the end-to-end speedup relative to
autoregressive decoding.}
\label{tab:qa}
\begin{tabular}{llccc}
\toprule
Benchmark & Method & Output length & $\tau$ & Speedup \\
\midrule
\multirow{3}{*}{Video-MME (reasoning)}
 & Autoregressive & 157 & -- & $1.000\times$ \\
 & DFlash         & 161 & \textbf{2.647} & $1.235\times$ \\
 & \method{}      & 161 & 2.613 & $\mathbf{1.623\times}$ \\
\midrule
\multirow{2}{*}{MINERVA (50 questions)}
 & DFlash    & 517 & 3.000 & $1.346\times$ \\
 & \method{} & 517 & \textbf{3.012} & $\mathbf{1.976\times}$ \\
\bottomrule
\end{tabular}
\end{table}

\subsection{Ablation Studies}
\label{sec:ablations}

\paragraph{Effect of Dynamic Context Retrieval.}
We evaluate dynamic context retrieval with Qwen3-VL-8B on
the Video-MME long split, varying the local window size
$w\in\{256,512,1024\}$ and block budget
$K\in\{1,4,16,32,64\}$.
The same clips are evaluated under three context settings,
denoted 32K, 64K, and 128K, with median prefill lengths of
35.9K, 71.7K, and 143.3K tokens, respectively.

\begin{figure}[t]
\centering
\includegraphics[width=0.95\linewidth]{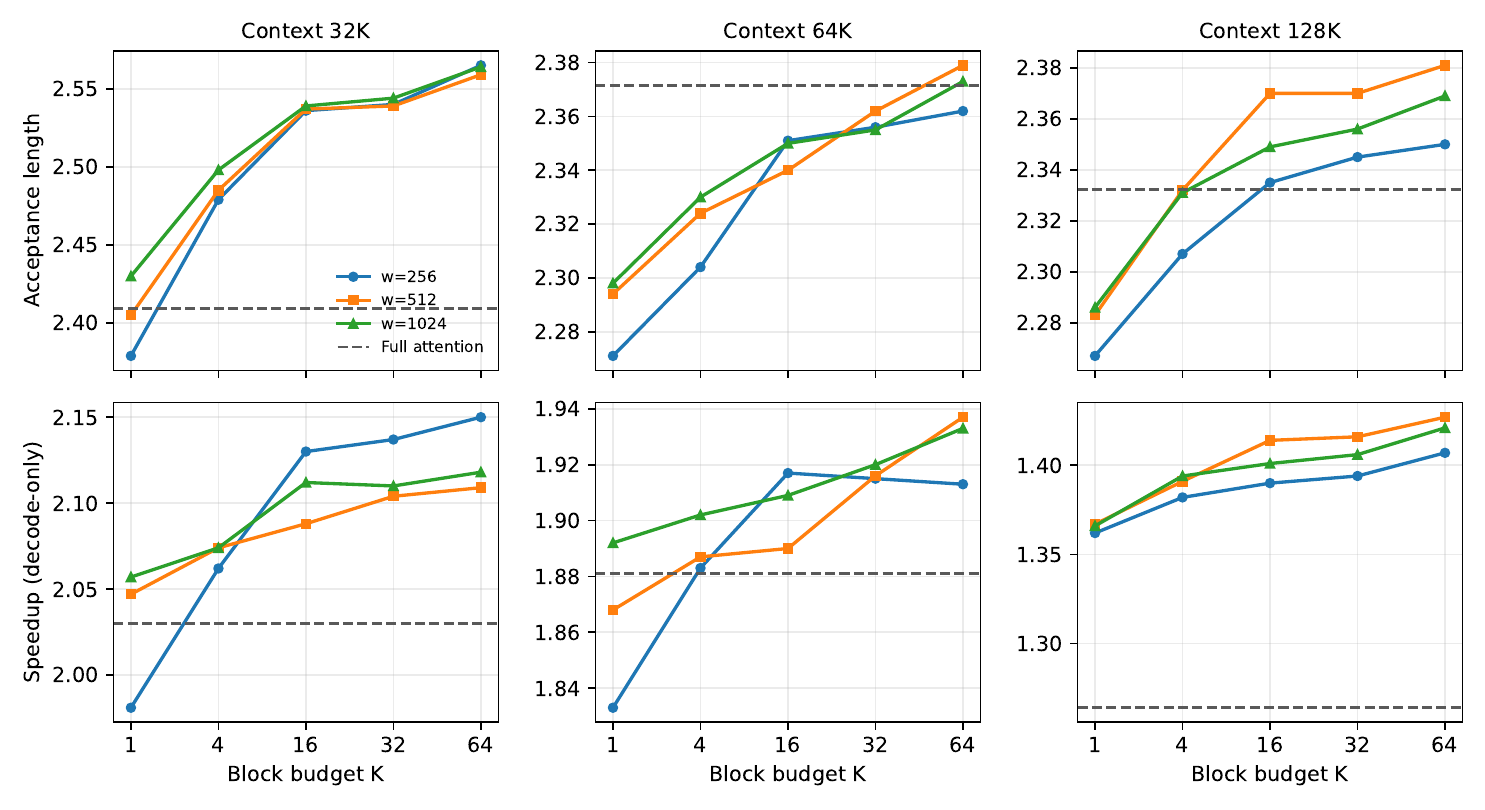}
\caption{\textbf{Effect of dynamic context retrieval.}
Acceptance length (top) and decode-only speedup over
autoregressive decoding (bottom) for Qwen3-VL-8B on
the Video-MME long split.
Dashed lines denote full attention.
The budget $K$ includes the initial block;
$K=1$ disables remote retrieval.}
\label{fig:context-budget}
\end{figure}

Figure~\ref{fig:context-budget} shows that acceptance length
increases monotonically with the remote block budget across
all three context settings.
Adding remote retrieval to a smaller local window yields
higher acceptance than enlarging the local window alone.
This suggests that access to distant evidence is more useful
for draft prediction than restricting additional context
access to recent tokens.
At 64K, several sparse configurations achieve higher speedup
than full attention despite lower acceptance, showing that
reduced drafting cost can outweigh the reduction in accepted
tokens per step.

With $K=64$, the configurations using $w=512$ or $w=1024$
exceed full-attention acceptance across all three context
settings.
These results suggest that selectively accessing context can
improve agreement between draft and target predictions,
in addition to reducing attention cost.
Detailed results are provided in
Appendix~\ref{app:budget}.

\paragraph{Prefix aggregation.}
On Qwen3-VL-8B, we compare anchor-only routing,
uniform aggregation, and thre proposed prefix-aware aggregation with $\gamma=7$
(Table~\ref{tab:ablation-aggregation}).
The weaker performance of uniform aggregation suggests that
equally weighting all draft queries can dilute routing signals
with less certain predictions from later positions.
Restricting routing to the anchor query avoids this effect but
may miss context needed by subsequent predictions.
Prefix-aware aggregation incorporates queries from the entire
draft block while assigning greater weight to early positions,
whose correctness determines how much of the block can be accepted.

\paragraph{Visual block ordering.}
We compare frame-major raster order with 3D Hilbert ordering
at temporal depths $C\in\{2,4\}$ on Qwen3-VL-8B
(Table~\ref{tab:ablation-ordering}).
At $C=2$, Hilbert ordering improves speedup without reducing
acceptance length.
Extending the traversal to $C=4$ yields smaller gains,
suggesting that grouping tokens across a wider temporal span
does not necessarily improve block retrieval.
Traversing pairs of adjacent frames achieves the best speedup
among the evaluated settings.

\begin{table*}[t]
\centering
\small
\setlength{\tabcolsep}{3pt}
\begin{minipage}[t]{0.48\textwidth}
    \centering
    \caption{\textbf{Prefix aggregation.}
    Mean acceptance length on VDC.
    $\Delta\tau$ is the paired difference from prefix-aware
    aggregation, reported as mean $\pm$ standard error.}
    \label{tab:ablation-aggregation}
    \begin{tabular*}{\linewidth}{@{\extracolsep{\fill}}lcc@{}}
        \toprule
        Aggregation & $\tau$ & $\Delta\tau$ \\
        \midrule
        Uniform
        & 3.340 & $-0.242 \pm 0.028$ \\
        Anchor only
        & 3.566 & $-0.016 \pm 0.008$ \\
        Prefix-aware
        & \textbf{3.581} & -- \\
        \bottomrule
    \end{tabular*}
\end{minipage}
\hfill
\begin{minipage}[t]{0.48\textwidth}
    \centering
    \caption{\textbf{Visual block ordering.}
    Mean acceptance length on VDC.
    $\Delta\tau$ is the paired difference from raster order,
    reported as mean $\pm$ standard error.}
    \label{tab:ablation-ordering}
    \begin{tabular*}{\linewidth}{@{\extracolsep{\fill}}lcc@{}}
        \toprule
        Ordering & $\tau$ & $\Delta\tau$ \\
        \midrule
        Raster
        & 3.552 & -- \\
        Hilbert 3D ($C=2$)
        & \textbf{3.581} & $+0.030 \pm 0.013$ \\
        Hilbert 3D ($C=4$)
        & 3.554 & $+0.002 \pm 0.015$ \\
        \bottomrule
    \end{tabular*}
\end{minipage}
\end{table*}

\paragraph{Same-budget retrieval policies.}
Table~\ref{tab:same-budget} compares retrieval policies at the 128K setting under an identical
budget of $2{,}560$ keys per draft step ($w=512$, $c=32$, $K=64$). Each ablation removes one
component of \method{}, and the sliding window reads only the $2{,}560$ most recent tokens.
Per-cycle cost is closely matched across policies (33.2--33.5\,ms). Removing prefix-aware
aggregation or Hilbert ordering lowers $\tau$ by 0.019--0.033 and decode-only speedup by
0.5--1.5\%, and the sliding window gives the lowest of both
(Appendix~\ref{app:same-budget}).

\begin{table}[!ht]
\centering
\small
\caption{Retrieval policies at $2{,}560$ keys per draft step (Video-MME long, 128K).
$\Delta\tau$: paired per-clip difference from \method{} (mean $\pm$ standard error).}
\label{tab:same-budget}
\begin{tabular}{lccc}
\toprule
Policy & $\tau$ & $\Delta\tau$ & Decode-only speedup \\
\midrule
\method{} (prefix-aware, Hilbert $C=2$) & \textbf{2.401} & -- & $\mathbf{1.525\times}$ \\
Anchor-only routing & 2.368 & $-0.033\pm0.020$ & $1.502\times$ \\
Uniform aggregation & 2.375 & $-0.026\pm0.015$ & $1.505\times$ \\
Raster order & 2.381 & $-0.019\pm0.014$ & $1.517\times$ \\
Sliding window ($2{,}560$ recent tokens) & 2.333 & $-0.068\pm0.027$ & $1.494\times$ \\
\bottomrule
\end{tabular}
\end{table}

\paragraph{Applicability to pre-trained drafters.}
We examine whether sparse context attention can be applied
to existing block-diffusion drafters without additional training.
We first evaluate the official Qwen3-8B DFlash checkpoint
\citep{dflash} on HotpotQA, Qasper, and GovReport from
LongBench \citep{longbench}.
For these text-only tasks, tokens retain their original order
without visual reordering.
Full and Sparse use identical checkpoint weights and inputs.
Table~\ref{tab:pretrained-applicability} shows improvements in
both acceptance length and end-to-end speedup across all
evaluated settings, with larger relative speed gains at 16K
than at 8K.

\begin{table}[t]
\centering
\small
\setlength{\tabcolsep}{3pt}
\caption{\textbf{Applicability to a pre-trained text drafter.}
Mean acceptance length ($\tau$) and end-to-end speedup over
autoregressive decoding on LongBench using the official
Qwen3-8B DFlash checkpoint.
Note that HotpotQA and Qasper do not have 32K context samples.}
\label{tab:pretrained-applicability}
\begin{tabular*}{\linewidth}{@{\extracolsep{\fill}}ll*{6}{c}@{}}
\toprule
\multirow{2}{*}{Context} & \multirow{2}{*}{Attention}
 & \multicolumn{2}{c}{HotpotQA}
 & \multicolumn{2}{c}{Qasper}
 & \multicolumn{2}{c}{GovReport} \\
\cmidrule(lr){3-4}
\cmidrule(lr){5-6}
\cmidrule(lr){7-8}
 & & $\tau$ & Speedup & $\tau$ & Speedup & $\tau$ & Speedup \\
\midrule
\multirow{2}{*}{8K}
 & Full   & 2.350 & $1.830\times$ & 2.097 & $1.663\times$ & 2.361 & $1.806\times$ \\
 & Sparse & \textbf{2.391} & $\mathbf{1.960\times}$ & \textbf{2.240} & $\mathbf{1.897\times}$ & \textbf{2.591} & $\mathbf{2.035\times}$ \\
\midrule
\multirow{2}{*}{16K}
 & Full   & 2.542 & $1.341\times$ & 1.566 & $0.894\times$ & 1.767 & $1.166\times$ \\
 & Sparse & \textbf{3.478} & $\mathbf{1.824\times}$ & \textbf{1.949} & $\mathbf{1.086\times}$ & \textbf{2.264} & $\mathbf{1.547\times}$ \\
\midrule
\multirow{2}{*}{32K}
 & Full   & -- & -- & -- & -- & 1.483 & $0.717\times$ \\
 & Sparse & -- & -- & -- & -- & \textbf{2.029} & $\mathbf{1.090\times}$ \\
\bottomrule
\end{tabular*}
\end{table}

We further evaluate the official Qwen3.5-9B DFlash checkpoint,
which was trained with sliding-window attention in all draft
layers except the final full-attention layer.
We replace attention in either the final layer
(last) or every layer (all).
Replacing all draft attention layers maintains acceptance
on VDC and MVBench, where input contexts are approximately
9--10K tokens long, but substantially reduces acceptance
on the longer LongVideoBench and Video-MME inputs.
This degradation likely reflects a mismatch between the
local attention pattern used during training and the distant
context introduced by retrieval, which becomes more pronounced
as context length increases.
Replacing only the full-attention layer preserves the original
local attention pattern in the remaining layers and improves
both acceptance and speedup across all four benchmarks (Table~\ref{tab:pretrained-qwen35}).

\begin{table}[t]
\centering
\small
\setlength{\tabcolsep}{3pt}
\caption{\textbf{Selective application to a pre-trained drafter.}
Mean acceptance length ($\tau$) and end-to-end speedup over
autoregressive decoding using the official Qwen3.5-9B DFlash
checkpoint at temperature $0$.
Sparse attention replaces the final full-attention layer
(last) or all draft attention layers (all), without additional training.}
\label{tab:pretrained-qwen35}
\begin{tabular*}{\linewidth}{@{\extracolsep{\fill}}l*{6}{c}@{}}
\toprule
\multirow{2}{*}{Benchmark}
 & \multicolumn{2}{c}{DFlash}
 & \multicolumn{2}{c}{\method{} (last)}
 & \multicolumn{2}{c}{\method{} (all)} \\
\cmidrule(lr){2-3}
\cmidrule(lr){4-5}
\cmidrule(lr){6-7}
 & $\tau$ & Speedup & $\tau$ & Speedup & $\tau$ & Speedup \\
\midrule
VDC
 & 3.392 & $1.492\times$
 & 3.409 & $1.493\times$
 & \textbf{3.429} & $\mathbf{1.497\times}$ \\
MVBench
 & 3.626 & $1.497\times$
 & \textbf{3.649} & $\mathbf{1.515\times}$
 & 3.645 & $1.497\times$ \\
LongVideoBench
 & 3.622 & $1.287\times$
 & \textbf{3.654} & $\mathbf{1.379\times}$
 & 2.540 & $1.055\times$ \\
Video-MME
 & 3.527 & $1.296\times$
 & \textbf{3.567} & $\mathbf{1.383\times}$
 & 2.674 & $1.132\times$ \\
\bottomrule
\end{tabular*}
\end{table}

\section{Conclusion}

We presented \method{}, a parameter-free sparse context attention
framework for long-video speculative decoding.
The framework reduces repeated context access during drafting
while retaining the complete history for subsequent retrieval.
Prefix-aware aggregation and locality-aware reordering improve
block selection by accounting for prefix acceptance and the
spatiotemporal structure of video.
Experiments with Qwen3-VL-8B and Qwen3.5-9B across four video
benchmarks demonstrate improved average end-to-end speedup
over full-attention drafting using identical checkpoint weights.
Ablations further show that selective retrieval can improve
draft--target agreement even beyond full attention.
The method also applies to full-attention layers in pre-trained
block-diffusion drafters without additional training.
These results demonstrate that selecting context at inference
time can improve both draft acceptance and decoding speed
without updating the drafter's parameters.

\section*{Declaration of Generative AI Use}

Generative AI assistance was limited to language editing to enhance the manuscript’s clarity, grammatical accuracy, and phrasing. It played no role in developing the research methodology, formulating hypotheses or theoretical claims, planning experiments, interpreting findings, or drawing scientific conclusions. The authors reviewed and approved all revisions and accept full responsibility for the final manuscript.

\bibliographystyle{iclr2027_conference}
\bibliography{iclr2027_conference}

\clearpage
\appendix

\section{Sparse Attention Kernel}
\label{app:kernel}

We implement draft attention with a fused Triton kernel that
reads selected keys and values directly from the KV cache,
without materializing an intermediate gathered KV buffer.
Each program processes one query head in two passes:
the window pass covers the recent context and current draft
block, and the retrieved pass processes the router-selected
blocks.
The initial blocks are included in the selected list through
forced selection by the router.
Query heads within a GQA group share the same selected blocks.

Both passes maintain a shared online-softmax state following
FlashAttention-2 \citep{flashattention2}.
The running maximum, normalization sum, and output accumulator
are carried across the two passes, with normalization performed
only after the final tile.
Entries appearing in both passes are processed twice;
the kernel performs no additional deduplication.
For retrieval blocks of width $c$, each tile of width $B_N$
packs $P_B=B_N/c$ selected blocks, where $B_N$ is a multiple
of $c$.
Inputs are loaded in BF16, while softmax statistics and output
accumulation use FP32.

Visual reordering is implemented through an index map computed
once during prefill and reused throughout decoding.
Both passes apply this map when resolving logical token indices
to KV locations; the cache itself is not physically reordered.
All block-index, permutation, and KV loads are masked to exclude
invalid entries.

Algorithm~\ref{alg:sparse-kernel} describes the two passes,
and Algorithm~\ref{alg:attend} gives their shared attention update.
Here, $T$ includes the current draft block, $w_0$ denotes the
window start, and $G$ is the number of query heads per KV head.
For $Q_M$ query positions and head dimension $D$,
$m,\ell\in\mathbb{R}^{Q_M}$ and
$A\in\mathbb{R}^{Q_M\times D}$.
The window is nonempty ($w_0<T$), so the first tile establishes
finite running maxima before subsequent tiles are processed.
\textsc{MaskedLoad} reads only valid entries and returns zero
for masked entries.
In \textsc{Attend}, $Q_h$, $\mathbf K$, $\mathbf V$, and $s$
are inherited from the calling program.

\begin{algorithm}[H]
\caption{Sparse attention for one draft block}
\label{alg:sparse-kernel}
\small
\begin{algorithmic}[1]
\REQUIRE Queries $Q$, KV cache $\mathbf K,\mathbf V$,
         selected block lists $\mathcal B_g$, optional index map $\pi$
\REQUIRE Window start $w_0$, KV length $T$, block width $c$,
         tile width $B_N$, GQA ratio $G$, softmax scale $s$
\STATE $P_B\leftarrow B_N/c$;
       $\boldsymbol\lambda\leftarrow[0,B_N)$

\FOR{each query head $h$ in parallel}
    \STATE $g\leftarrow\lfloor h/G\rfloor$;
           $Q_h\leftarrow Q[h,:,:]$
    \STATE $m\leftarrow[-\infty]^{Q_M}$;
           $\ell\leftarrow[0]^{Q_M}$;
           $A\leftarrow0^{Q_M\times D}$

    \STATE \textit{Window pass}
    \FOR{$n=w_0$ \textbf{to} $T-1$ \textbf{step} $B_N$}
        \STATE $\mathbf j\leftarrow n+\boldsymbol\lambda$;
               $v\leftarrow\mathbf j<T$
        \IF{$\pi$ is provided}
            \STATE $\mathbf j\leftarrow
                   \textsc{MaskedLoad}(\pi,\mathbf j,v)$
        \ENDIF
        \STATE $(m,\ell,A)\leftarrow
               \textsc{Attend}(g,\mathbf j,v;m,\ell,A)$
    \ENDFOR

    \STATE \textit{Retrieved pass}
    \FOR{$i=0$ \textbf{to} $|\mathcal B_g|-1$
         \textbf{step} $P_B$}
        \STATE $\mathbf t\leftarrow
               i+\lfloor\boldsymbol\lambda/c\rfloor$;
               $\mathbf r\leftarrow\boldsymbol\lambda\bmod c$
        \STATE $v\leftarrow\mathbf t<|\mathcal B_g|$
        \STATE $\mathbf b\leftarrow
               \textsc{MaskedLoad}(\mathcal B_g,\mathbf t,v)$
        \STATE $\mathbf j\leftarrow c\,\mathbf b+\mathbf r$;
               $v\leftarrow v\land(\mathbf j<T)$
        \IF{$\pi$ is provided}
            \STATE $\mathbf j\leftarrow
                   \textsc{MaskedLoad}(\pi,\mathbf j,v)$
        \ENDIF
        \STATE $(m,\ell,A)\leftarrow
               \textsc{Attend}(g,\mathbf j,v;m,\ell,A)$
    \ENDFOR

    \STATE $\mathrm{Out}[h,:,:]\leftarrow
           \operatorname{diag}(\ell)^{-1}A$
\ENDFOR
\end{algorithmic}
\end{algorithm}

\begin{algorithm}[t]
\caption{\textsc{Attend}: shared online-softmax update}
\label{alg:attend}
\small
\begin{algorithmic}[1]
\REQUIRE KV head $g$, token indices $\mathbf j$,
         validity mask $v$, state $(m,\ell,A)$
\STATE $K_t\leftarrow
       \textsc{MaskedLoad}(\mathbf K_g,\mathbf j,v)$;
       $V_t\leftarrow
       \textsc{MaskedLoad}(\mathbf V_g,\mathbf j,v)$
\STATE $S\leftarrow s\,Q_hK_t^\top$
\STATE $S\leftarrow\operatorname{where}(v,S,-\infty)$
\STATE $m'\leftarrow\max(m,\operatorname{rowmax}(S))$
\STATE $P\leftarrow\exp(S-m')$;
       $\alpha\leftarrow\exp(m-m')$
\STATE $\ell\leftarrow
       \alpha\odot\ell+\operatorname{rowsum}(P)$
\STATE $A\leftarrow\operatorname{diag}(\alpha)A+PV_t$
\STATE $m\leftarrow m'$
\RETURN $(m,\ell,A)$
\end{algorithmic}
\end{algorithm}

\section{Retrieval Analyses}
\label{app:budget}

Tables~\ref{tab:budget-accept} and~\ref{tab:budget-speedup} give the full grid summarised by
Figure~\ref{fig:context-budget}: Qwen3-VL-8B on the Video-MME long split, clips longer than
$600$\,s sampled at $2$\,fps under a fixed $256$\,Mi total-pixel budget, 
$256$ generated tokens. The three context columns are formed by capping the decoded frame count
at $586$, $1170$ and $2340$; the cap binds on all but the shortest videos, giving median prefills
of $35{,}928$, $71{,}660$ and $143{,}288$ tokens.
The budget $K$ counts the always-visible initial block ($k_{\mathrm{init}}=1$,
$k_{\mathrm{global}}=K-1$), so $K=1$ routes nothing and reads only the initial block and the local
window $w$. The last column is the same checkpoint run with full attention.

\begin{table}[h]
\centering
\small
\setlength{\tabcolsep}{5pt}
\caption{Acceptance length $\tau$ under varying local window size $w$ and block budget $K$.}
\label{tab:budget-accept}
\begin{tabular}{llccccc c}
\toprule
context & $w$ & $K{=}1$ & $K{=}4$ & $K{=}16$ & $K{=}32$ & $K{=}64$ & full \\
\midrule
\multirow{3}{*}{32K} & $256$ & 2.379 & 2.479 & 2.536 & 2.540 & 2.565 & \multirow{3}{*}{2.409} \\
 & $512$ & 2.405 & 2.485 & 2.537 & 2.539 & 2.559 & \\
 & $1024$ & 2.430 & 2.498 & 2.539 & 2.544 & 2.564 & \\
\midrule
\multirow{3}{*}{64K} & $256$ & 2.271 & 2.304 & 2.351 & 2.356 & 2.362 & \multirow{3}{*}{2.371} \\
 & $512$ & 2.294 & 2.324 & 2.340 & 2.362 & 2.379 & \\
 & $1024$ & 2.298 & 2.330 & 2.350 & 2.355 & 2.373 & \\
\midrule
\multirow{3}{*}{128K} & $256$ & 2.267 & 2.307 & 2.335 & 2.345 & 2.350 & \multirow{3}{*}{2.332} \\
 & $512$ & 2.283 & 2.332 & 2.370 & 2.370 & 2.381 & \\
 & $1024$ & 2.286 & 2.331 & 2.349 & 2.356 & 2.369 & \\
\bottomrule
\end{tabular}
\end{table}

\begin{table}[h]
\centering
\small
\setlength{\tabcolsep}{5pt}
\caption{Decode-only speedup under varying local window size $w$ and block budget $K$.}
\label{tab:budget-speedup}
\begin{tabular}{llccccc c}
\toprule
context & $w$ & $K{=}1$ & $K{=}4$ & $K{=}16$ & $K{=}32$ & $K{=}64$ & full \\
\midrule
\multirow{3}{*}{32K} & $256$ & 1.981$\times$ & 2.062$\times$ & 2.130$\times$ & 2.137$\times$ & 2.150$\times$ & \multirow{3}{*}{2.030$\times$} \\
 & $512$ & 2.047$\times$ & 2.074$\times$ & 2.088$\times$ & 2.104$\times$ & 2.109$\times$ & \\
 & $1024$ & 2.057$\times$ & 2.074$\times$ & 2.112$\times$ & 2.110$\times$ & 2.118$\times$ & \\
\midrule
\multirow{3}{*}{64K} & $256$ & 1.833$\times$ & 1.883$\times$ & 1.917$\times$ & 1.915$\times$ & 1.913$\times$ & \multirow{3}{*}{1.881$\times$} \\
 & $512$ & 1.868$\times$ & 1.887$\times$ & 1.890$\times$ & 1.916$\times$ & 1.937$\times$ & \\
 & $1024$ & 1.892$\times$ & 1.902$\times$ & 1.909$\times$ & 1.920$\times$ & 1.933$\times$ & \\
\midrule
\multirow{3}{*}{128K} & $256$ & 1.362$\times$ & 1.382$\times$ & 1.390$\times$ & 1.394$\times$ & 1.407$\times$ & \multirow{3}{*}{1.264$\times$} \\
 & $512$ & 1.367$\times$ & 1.391$\times$ & 1.414$\times$ & 1.416$\times$ & 1.427$\times$ & \\
 & $1024$ & 1.366$\times$ & 1.394$\times$ & 1.401$\times$ & 1.406$\times$ & 1.421$\times$ & \\
\bottomrule
\end{tabular}
\end{table}

\paragraph{Same-budget retrieval policies.}
\label{app:same-budget}
All policies in Table~\ref{tab:same-budget} run on the same kernel, and \method{} uses Hilbert
ordering with $C=2$. To observe only the effect of the retrieval policy, the grid in
Tables~\ref{tab:budget-accept} and~\ref{tab:budget-speedup} does not apply Hilbert reordering,
and the raster row of Table~\ref{tab:same-budget} reproduces its acceptance length
($\tau=2.381$).

\section{Implementation and Evaluation Details}
\label{app:implementation_detail}

\method{} is applied to a compatible DFlash checkpoint with its weights frozen.
This section describes the preparation of the Qwen3-VL-8B and Qwen3.5-9B
DFlash checkpoints used in the main experiments.
For each target, DFlash and \method{} use the same resulting checkpoint.
The official DFlash checkpoints used in
Table~\ref{tab:pretrained-applicability} and
Table~\ref{tab:pretrained-qwen35}
were not trained with the settings described here.

\paragraph{Draft architecture.}
The drafter configurations for Qwen3-VL-8B and Qwen3.5-9B are based on
the official DFlash configurations for Qwen3-8B and Qwen3.5-9B,
respectively~\citep{dflash}.
Settings not specified below follow these official configurations.
Every drafter parameter is initialised randomly.
The Qwen3-VL-8B and Qwen3.5-9B drafters contain $5$ and $6$
full-attention layers, respectively.
Both use a hidden size of $4{,}096$, an intermediate size of $12{,}288$,
$32$ query heads, and $8$ key/value heads with a head dimension of $128$,
and retain the target's vocabulary and tokenizer.
Target hidden states are extracted from layers $\{3,9,17,25,33\}$
of the $36$-layer Qwen3-VL-8B and
$\{3,5,9,13,17,21,25,29\}$ of the $32$-layer Qwen3.5-9B.
Both drafters use a block size of $16$.

\paragraph{Training.}
The target remains frozen while the drafter is trained using the
SpecForge framework~\citep{specforge}.
We use the DFlash cross-entropy objective with position-dependent
loss weighting and a decay scale of $\gamma=7$.
Both training stages use full context attention.
Training uses AdamW with a cosine learning-rate schedule and
a warm-up ratio of $0.04$.
Stage 1 samples $64$ frames per video;
Stage 2 samples at $2$\,fps with a maximum of $256$ frames.
All runs use $8$ B200 GPUs with a per-device batch size of $2$,
giving an effective batch size of $16$.
Table~\ref{tab:checkpoint} summarises the training settings.

\begin{table}[t]
\centering
\small
\caption{DFlash training settings.
Stage 2 is initialised from the Stage-1 checkpoint.}
\label{tab:checkpoint}
\begin{tabular}{lcc}
\toprule
 & Stage 1 & Stage 2 \\
\midrule
Data & LLaVA-Hound $+$ ShareGPT4Video & LLaVA-Video \\
Maximum length & $8{,}192$ & $16{,}384$ \\
Schedule & $3$ epochs & $6{,}250$ steps \\
Learning rate & $6\times10^{-4}$ & $1\times10^{-4}$ \\
Batch size per device & $2$ & $2$ \\
GPUs & $8\times$B200 & $8\times$B200 \\
\bottomrule
\end{tabular}
\end{table}

\paragraph{Timing.}
\label{app:timing}
End-to-end timing uses CUDA-synchronized wall-clock time around the full generation call for
every method. The timed region includes visual encoding, target prefill, routing-key
construction, reordering, block retrieval, drafting, and verification, including acceptance and
cache truncation. Only CPU preprocessing (video decoding, frame sampling, and tokenization) is
cached before timing, and it is identical across methods. The first clip of each benchmark is
used for three warm-up runs of the baseline and every method. End-to-end speedup is the mean
over clips of the per-clip throughput ratio to autoregressive decoding on the same clip.
Decode-only speedup subtracts the target prefill time measured in the autoregressive pass.

Table~\ref{tab:perclip} reports the variation across clips of the Qwen3-VL-8B end-to-end
speedups in Table~\ref{tab:main}. Both methods are evaluated on the same clips. Across all four
benchmarks and both temperatures, \method{} achieves the same or higher mean end-to-end speedup,
with a lower standard deviation across clips. In three additional runs of the LongVideoBench and
Video-MME measurements at $T=0$, $\tau$ and the output length are identical to
Table~\ref{tab:main} on every clip, and each method's mean end-to-end speedup, computed against
the autoregressive reference of Table~\ref{tab:main}, varies by at most $1.1\%$ across runs.

\begin{table}[h]
\centering
\small
\setlength{\tabcolsep}{5pt}
\caption{End-to-end speedup over autoregressive decoding on Qwen3-VL-8B
(mean $\pm$ standard deviation across clips).}
\label{tab:perclip}
\begin{tabular}{llcccc}
\toprule
 & Method & VDC & MVBench & LongVideoBench & Video-MME \\
\midrule
\multirow{2}{*}{$T=0$}
 & DFlash    & $2.788\pm0.255$ & $2.439\pm0.383$ & $1.126\pm0.198$ & $1.342\pm0.590$ \\
 & \method{} & $2.843\pm0.240$ & $2.458\pm0.271$ & $1.823\pm0.196$ & $1.953\pm0.360$ \\
\midrule
\multirow{2}{*}{$T=1$}
 & DFlash    & $2.093\pm0.206$ & $1.887\pm0.292$ & $0.878\pm0.176$ & $1.036\pm0.413$ \\
 & \method{} & $2.093\pm0.188$ & $1.921\pm0.195$ & $1.499\pm0.140$ & $1.555\pm0.216$ \\
\bottomrule
\end{tabular}
\end{table}

\paragraph{Baselines.}
\label{app:baselines}
All baselines use the same harness, clips, prompts, frame and pixel budgets, generation length,
and autoregressive reference as DFlash and \method{}, with batch size 1 on one B200 GPU. Target
prefill and autoregressive decoding use FlashAttention-2. We port SpecVLM, ViSpec, and MSD from
their official code to Qwen3-VL and Qwen3.5, adding GatedDeltaNet state rollback for Qwen3.5.
SpecVLM is training-free. We swept layer skipping, draft-tree depth, and frame and resolution
budgets, and Table~\ref{tab:main} reports the fastest setting found, which uses a fixed draft
tree with 25 nodes, depth 5, and top-$k$ 10. ViSpec and MSD keep the drafter architectures and
the EAGLE-2 dynamic draft tree of their papers (30 tokens, depth 3, top-$k$ 8), and are retrained
for each target on the same data as DFlash (Section~\ref{sec:setup}).

Tree verification requires an explicit attention mask, which the FlashAttention-2 kernel does not accept. The official implementations of the three baselines likewise verify the tree without FlashAttention-2, and we run it with PyTorch scaled dot-product attention. On Qwen3-VL-8B, verifying a 30-token
tree rises from $0.92\times$ the cost of one autoregressive step at 2K tokens to $2.60\times$
at 20K, while single-token decoding stays nearly flat over this range. Sequential drafting adds
further cost: SpecVLM requires five full-model passes per cycle, and MSD reads the full visual
context at every draft step. Together, these costs keep measured speedups near or below
$1\times$ on long-video contexts. The baselines do accelerate at shorter contexts. For example,
ViSpec reaches $1.77\times$ at 4.5K tokens.

\section{Additional Evaluations}

\subsection{Results across Model Sizes}
\label{app:model-sizes}

We evaluate \method{} with Qwen3.5-4B, Qwen3.5-9B, and
Qwen3.5-27B using their official DFlash checkpoints on the
same 50 Video-MME clips and evaluation protocol as the main
experiments.
For each checkpoint, we replace only the final full-attention
layer with sparse context attention, retaining the remaining
sliding-window layers without additional training.
Table~\ref{tab:model-sizes} shows that \method{} improves
acceptance length, end-to-end speedup, and decode-only speedup
over DFlash across all three target model sizes.

\begin{table}[H]
\centering
\small
\setlength{\tabcolsep}{4pt}
\caption{\textbf{Results across target model sizes.}
Acceptance length ($\tau$), end-to-end speedup, and decode-only
speedup on 50 Video-MME clips.
DFlash and \method{} use identical checkpoint weights.
Both speedups are relative to autoregressive decoding.}
\label{tab:model-sizes}
\begin{tabular*}{\linewidth}{@{\extracolsep{\fill}}llccc@{}}
\toprule
Target & Method & $\tau$ & E2E speedup & Decode speedup \\
\midrule
\multirow{2}{*}{Qwen3.5-4B}
 & DFlash    & 3.158 & $1.159\times$ & $1.240\times$ \\
 & \method{} & \textbf{3.202}
             & $\mathbf{1.215\times}$
             & $\mathbf{1.342\times}$ \\
\midrule
\multirow{2}{*}{Qwen3.5-9B}
 & DFlash    & 3.315 & $1.171\times$ & $1.271\times$ \\
 & \method{} & \textbf{3.369}
             & $\mathbf{1.237\times}$
             & $\mathbf{1.411\times}$ \\
\midrule
\multirow{2}{*}{Qwen3.5-27B}
 & DFlash    & 3.430 & $1.373\times$ & $1.491\times$ \\
 & \method{} & \textbf{3.468}
             & $\mathbf{1.387\times}$
             & $\mathbf{1.511\times}$ \\
\bottomrule
\end{tabular*}
\end{table}

\subsection{Query-Driven Video Question Answering}
\label{app:qa}
We evaluate query-driven reasoning with Qwen3-VL-8B at $T=0$. On Video-MME, we pair the 50
videos of Table~\ref{tab:main} with their original multiple-choice questions and a reasoning
prompt, with up to 512 output tokens. On MINERVA \citep{minerva}, whose open-ended questions
combine evidence from several parts of a video, we sample videos with a fixed seed, with one
question per video, and generate up to $4{,}096$ tokens. On some MINERVA questions, the
output collapses into repetition (more than 30\% of 8-grams repeat an earlier 8-gram, or the
token limit is reached), which inflates acceptance. We skip these questions and report the first
50 questions in sampling order with non-collapsed outputs. The Video-MME prompt is
\begin{quote}\small\ttfamily
Please perform a detailed reasoning based on the provided video frames to answer the following
multiple-choice question selecting the best option from A through H and providing your final
response strictly in the format: 'Final Answer: \textless letter\textgreater.\\
\textless question\textgreater\\
A. \textless option A\textgreater\\
B. \textless option B\textgreater\ \ldots
\end{quote}
and the MINERVA prompt is
\begin{quote}\small\ttfamily
Answer the following question about the video. The answer may depend on several pieces of
evidence from different, possibly distant, parts of the video. First, break the question into
the sub-questions that must be answered. For each sub-question, locate the relevant moment, cite
its timestamp, and state what it shows. Then combine these findings to derive the answer,
explaining each step of the reasoning. Then state your final answer. Your answer must be at
least 200 words long.\\
Question: \textless question\textgreater
\end{quote}

Table~\ref{tab:qa} reports the results.

\section{Runtime Analysis}
\label{app:breakdown}
Table~\ref{tab:breakdown} times each phase of a DFlash cycle on both targets, next to one
autoregressive step (50 VDC clips with about 9K-token inputs, $T=0$, up to 512 generated tokens).
On Qwen3.5-9B, verifying a 16-token block costs about two autoregressive steps, almost entirely
because of the GatedDeltaNet layers, which cost $2.94\times$ a single step (47.1 vs.\ 16.0\,ms):
the recurrent state is updated token by token so that it can be restored to any accepted prefix.
Restoration itself is inexpensive.
Attention and MLP cost about the same as a single step on both targets.
The same pattern holds at $T=1$, where GatedDeltaNet verification costs $2.8\times$ a single step.

\begin{table}[h]
\centering
\small
\caption{Latency (ms) of one DFlash cycle and of one autoregressive (AR) step on 50 VDC clips,
$T=0$.}
\label{tab:breakdown}
\begin{tabular}{lcccc}
\toprule
 & \multicolumn{2}{c}{Qwen3-VL-8B} & \multicolumn{2}{c}{Qwen3.5-9B} \\
\cmidrule(lr){2-3}\cmidrule(lr){4-5}
 & Cycle & AR step & Cycle & AR step \\
\midrule
Drafting & 3.2 & & 5.8 & \\
Target forward (16-token verification) & 22.5 & 22.6 & 62.8 & 31.2 \\
\quad GatedDeltaNet & -- & -- & 47.1 & 16.0 \\
\quad Attention & 15.2 & 13.4 & 4.6 & 4.6 \\
\quad MLP & 3.0 & 3.5 & 3.4 & 3.3 \\
\quad Embeddings, norms, and LM head & 4.3 & & 7.7 & \\
Cache and state restoration & 0.1 & & 0.9 & \\
Sampling, acceptance, and bookkeeping & 0.9 & & 1.0 & \\
\midrule
Total per cycle & 26.7 & & 70.5 & \\
\bottomrule
\end{tabular}
\end{table}

\end{document}